\documentclass[10pt,twocolumn,letterpaper]{article}

\usepackage[pagenumbers]{cvpr} 

\definecolor{cvprblue}{rgb}{0.21,0.49,0.74}
\usepackage[pagebackref,breaklinks,colorlinks,allcolors=cvprblue]{hyperref}

\def\confName{CVPR}
\def\confYear{2027}

\newcommand{\method}{\textsc{AutoMind-DCAD}}

\newcommand{\benchmark}{\textsc{DeepGeoCAD}}

\newcommand{\TODO}[1]{}

\title{\method: Precise Geometric Question Answering \\ on Engineering Drawings with DXF-Native Geometric Understanding}
\author{Shuiqing Liu \and Ying Jiang \and Yang Yang \and Yuming Li \and Jicheng Zhao \and Fei Wang \and Shunyu Gou \and Changwang Zhang\footnote{Corresponding author} \and Hanling Yi \and Chuang Dai\\[4pt]
  NEXTAI Research Institute, Chery Group}

\begin{document}
\maketitle

\begin{abstract}

Vision-language models struggle to recover precise geometry from rasterized engineering drawings. We introduce \method{}, which combines rendered drawings with their native Drawing Exchange Format (DXF) representations for geometric question answering.
DXF entities are serialized into compact geo tokens using base-1000 numeric encoding. These tokens enter the backbone’s input sequence, while a bidirectional GeoEncoder supplies geometric memory through zero-initialized gated cross-attention. An eight-stage curriculum progressively develops numerical decoding, entity retrieval, and cross-modal grounding. We also construct the \benchmark{} benchmark from 904 real drawings, with color-anchored geometric questions and programmatically computed answers. On its 290-question held-out geometric test set, \method{} achieves 82.1\% accuracy, compared with 79.0\% for a raw-DXF text baseline fine-tuned on the same backbone and data, and 67.2\% for zero-shot Qwen3.8-Max. The code and benchmark construction pipeline will be released.
\end{abstract}

\section{Introduction}
\label{sec:intro}

Two-dimensional engineering drawings convey geometric specifications, annotations, and design intent throughout product development and manufacturing.
Precise question answering over engineering drawings requires linking visual entities to their geometric properties. Existing VLM-based approaches primarily analyze rasterized drawings, where exact vector coordinates are unavailable and small annotations can be difficult to read. In particular, 
MechVQA~\cite{kou2026mechvqa} paper's limitations section notes that its performance degrades on drawings with dense annotations, poor scan quality, or locally blurred regions, and AECV-Bench~\cite{kondratenko2026aecvbench} shows that general-purpose VLMs still fall substantially short in text extraction, object counting, and spatial-relation reasoning, and suggests exploring vector-native encoders that read CAD/IFC data directly. 


The Drawing Exchange Format (DXF) provides a complementary source of precise information by recording geometric entities, dimensions, text, and layers directly. Structured CAD representations have previously been used for sketch generation, solid modeling, segmentation, and reconstruction~\cite{wu2021deepcaddeepgenerativenetwork,seff2020sketchgraphs,lambourne2021brepnet,carrara2024vectorgraphnetgraphattentionnetworks,qin2025drawing2cadsequencetosequencelearningcad}. However, these approaches primarily focus on construction histories and topological representations
rather than annotation-grounded  reasoning  over 2D engineering drawings. We therefore study how to combine rendered drawings with their native DXF representations for precise geometric question answering.

\begin{figure*}[t]
\centering
\includegraphics[width=0.98\linewidth]{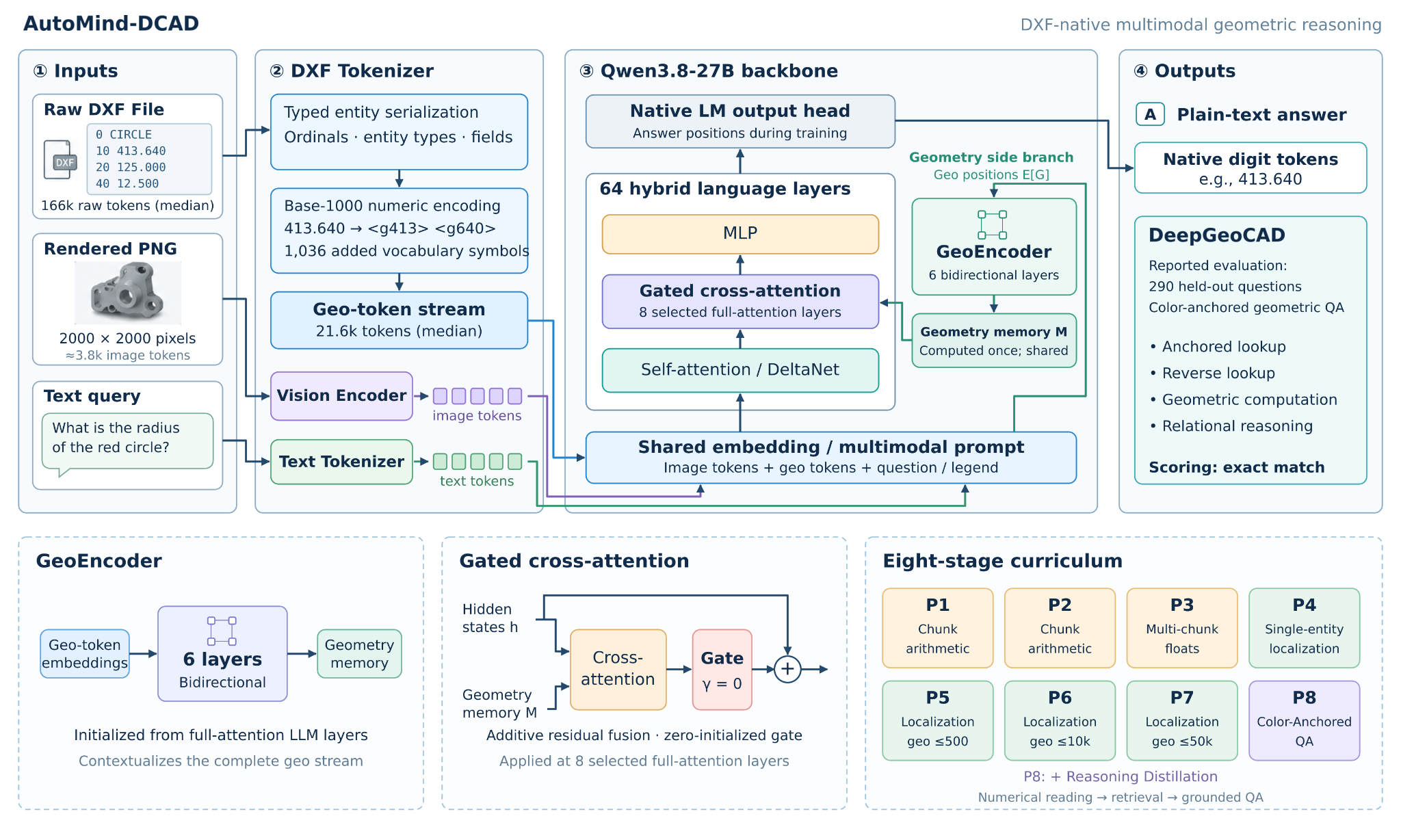}
\caption{Model architecture. The DXF drawing is serialized into a compact geo-token stream and
combined with the rendered image in the VLM prompt. Geo-token embeddings are processed through the model's main pathway, while a bidirectional GeoEncoder produces geometric memory, which is accessed through gated cross-attention and added to the backbone hidden states; the zero-initialized gates make the initial model equivalent to the base model on text-only inputs. }
\label{fig:arch}
\end{figure*}

Integrating DXF data into pretrained VLMs, however, is not straightforward: raw DXF is extremely long, with a median of 166k tokens per file, and its entity records carry no alignment with the visual and textual content of the drawing. We propose AutoMind-DCAD to address these challenges. AutoMind-DCAD first serializes DXF entities into a compact stream of geo tokens, compressing the median input to 21.6k tokens while retaining every numerical field in an invertible encoding. These tokens then reach the backbone through two complementary pathways: they enter the main input sequence, giving the model direct, token-level access to the numerical fields, and they are contextualized by a bidirectional GeoEncoder, whose geometric memory is fused into the backbone hidden states through gated cross-attention. Because this modality is new to the model, an eight-stage curriculum trains it progressively to decode the geo tokens, retrieve entities from long streams, and ground them in the rendered drawing.


We construct the \benchmark{} benchmark from 904 real drawings. The dataset contains programmatically verified, color-anchored  questions requiring geometric reasoning and semantic questions requiring engineering reasoning. We focus on the former in evaluating \method{} as it focuses more on precise numbers.  

We make the following contributions:
\begin{enumerate}
\item To our knowledge, we are the first to treat native DXF as a first-class input modality of a pretrained VLM for precise geometric QA. Our compact DXF tokenizer, combining typed entity serialization with an invertible base-1000 numeric encoding, reduces the median input from 166k raw-DXF tokens to 21.6k while preserving micrometer resolution.

\item We propose a dual-pathway geometry injection: geo tokens in the main sequence give the model bottom-up, token-level understanding of geometry, while a bidirectional GeoEncoder, initialized from the backbone LLM itself, injects contextualized, specialized geometric understanding. 

\item We design an eight-stage curriculum that trains the DXF tokenizer and GeoEncoder to master the new modality progressively, from chunk arithmetic through long-stream entity retrieval to color-anchored cross-modal QA. A same-data single-stage control collapses to 0.34 locate accuracy versus 0.985, isolating progressive staging, rather than data exposure, as the enabler. 

\item We construct the \benchmark{} benchmark, to our knowledge, the first benchmark for mechanical-drawing QA whose geometric answers are computed exactly from native DXF geometry and scored programmatically without an LLM judge, requiring models to jointly read the DXF and its rendered image, built from 904 real drawings. Its geometric-computation subset proves deep and diagnostic: Qwen3.8-Max attains only 47.5\%, providing a concrete testbed for advancing deep geometric computation in large models.

\item We validate AutoMind-DCAD on DeepGeoCAD's 290 held-out geometric questions, where it reaches 82.1\% exact-scored accuracy, 14.9 points over Qwen3.8-Max, showing that a 27B model reading geometry natively can outperform a flagship reading pixels plus raw DXF text. 
\end{enumerate}

\section{Related Work}
\label{sec:related}

\paragraph{Engineering drawing and CAD question answering.}
Recent works have explored the application of VLMs to question answering over engineering drawings and CAD models.
MechVQA~\cite{kou2026mechvqa} and AECV-Bench~\cite{kondratenko2026aecvbench} evaluate multimodal models on mechanical and engineering drawings, but rely primarily on rasterized images, which prevents precise geometry and structural information recovery.
SGP-Bench~\cite{qiu2025can} extends reasoning to symbolic 2D/3D CAD programs, while CAD-VQA~\cite{asgari2024determine} studies question answering over rendered 3D CAD models.
Recent systems, such as QueryCAD~\cite{kienle2025querycad}, augment LLMs with CAD-specific tools and segmentation models to retrieve precise geometric properties from CAD models.
Our work instead integrates rasterized engineering drawings with their native DXF representations for multimodal CAD question answering.

\paragraph{Structured CAD representations.}
A broad line of work represents CAD with explicit geometric structure rather than pixels.
VectorGraphNet~\cite{carrara2024vectorgraphnetgraphattentionnetworks} and BRepNet~\cite{lambourne2021brepnet} model geometric primitives and topology, while DeepCAD~\cite{wu2021deepcaddeepgenerativenetwork}, SketchGraphs~\cite{seff2020sketchgraphs}, and Vitruvion~\cite{seff2022vitruvion} encode construction histories or parametric sketches as structured sequences.
Drawing2CAD~\cite{qin2025drawing2cadsequencetosequencelearningcad} and CAD-Tokenizer~\cite{wang2026cadtokenizertextbasedcadprototyping} further demonstrate the benefits of preserving the native geometric structure for CAD generation and reconstruction.
CReFT-CAD~\cite{niu2026creft} provides aligned DXF, raster, script, STEP, and B-Rep representations, while its reasoning framework focuses on the rasterized orthographic views. 
These findings motivate a dedicated DXF encoding instead of treating DXF as plain text.

\paragraph{Large multimodal models on CAD.}
Large multimodal models (LMMs) have recently been applied to CAD understanding and generation.
CadVLM~\cite{wu2024eccv-cadvlm} and CAD-Coder~\cite{doris2025cadcoderopensourcevisionlanguagemodel} leverage pretrained VLMs for CAD generation, while CAD-Assistant~\cite{mallis2025cad} combines off-the-shelf multimodal models with CAD tools for interactive reasoning.
UniCAD~\cite{chen2026unicad} further demonstrates modality-specific encoders and shared multimodal representations for jointly addressing CAD generation and understanding.
Prior approaches include joint modeling of sketch primitives and images, CAD programs, and tool interactions. Our work focuses on DXF-derived channels for geometric QA on engineering drawings, complementing rendered appearances with selected numerical entity fields.

\paragraph{Tokenization of numbers, and gated fusion.}
Digit-level tokenization makes arithmetic reasoning challenging for LLMs~\cite{singh2024tokenization}, which has motivated dedicated number encodings such as xVal~\cite{golkar2023xval} and NumeroLogic~\cite{schwartz2024numerologic}.
Flamingo~\cite{alayrac2022flamingo} introduced zero-initialized gated cross-attention to inject a new modality into a pretrained language model without disturbing it.
Our design differs in two aspects: geometry is represented as vocabulary tokens in the main input sequence, with cross-attention providing  an additional pathway, and the cross-attention memory is generated by a bidirectional encoder initialized from the LLM itself.

\section{The Proposed \method{} Model} \label{sec:method}

\subsection{Problem Formulation and Overview}
\label{sec:overview}

Given a DXF file $D$, its rendered image $I$, and a question $q$, the model predicts a concise, verifiable answer $a$, optionally accompanied by a reasoning chain. Answers include numerical values, entity identifiers, counts, colors, and symbolic specifications. The image provides visual context and cross-modal anchors, whereas the DXF file supplies precise geometry and annotations that may not be recoverable from pixels.

\method{} serializes $D$ into a compact geo-token stream and processes it alongside the image and question. Geo tokens enter the pretrained VLM through an extended vocabulary, while a bidirectional GeoEncoder and zero-initialized gated cross-attention provide an auxiliary pathway to contextualized geometric memory. The model is trained through an eight-stage curriculum, from numerical decoding to cross-modal geometric QA.

\subsection{Geo-Token Encoding} \label{sec:encoding}

We first serialize the DXF file into a flat stream of typed entities, encoding all numerical values in base 1000.

\paragraph{Entity serialization.}
A DXF drawing represents geometry as typed entities in model space, including line segments (start/end points), circles (center/radius), arcs (center/radius/start and end angles), polylines (vertex sequences), dimensions (measured value and definition points), text annotations, among others.
We serialize these entities into a single flat geo-token stream.
Each entity forms a block that begins with the block's ordinal~$n$ in the stream, followed by the entity type and typed fields:
\begin{equation*}
[\mathrm{ID\_S}]\;\mathrm{enc}(n)\;[\mathrm{ID\_E}]\;
[\mathrm{ENT}]\;[\mathrm{TYPE}]\;t\;
\langle m_1\rangle\,\mathrm{enc}(v_1)\;\cdots
\end{equation*}
where $\mathrm{ENT}$ is the entity marker, $m_i$ is a field marker (e.g., \texttt{ABS\_X}, \texttt{RAD}, \texttt{ANG}, \texttt{START}, \texttt{END}, \texttt{NEG}), and $\mathrm{enc}(\cdot)$ is the numeric encoder below.
Localization tasks (P4--P7) refer to entities by ordinal (``entity~\#471''), so the referent is unambiguous within the geo stream. The color-anchored QA questions instead refer to entities by their highlight color, which is deliberately \emph{not} encoded in the geo stream. The rendering is an affine projection of the same DXF entities, so the correspondence between a colored region in the image and a geo block must be established by the model from the consistency between image positions and model-space coordinates. This cross-modal registration is exactly
the capability that the final stage is designed to train and the reverse-lookup dimension evaluates.
Truncation of overly long streams is performed in whole blocks, so block boundaries are also the truncation unit.
\TODO{REVIEW [P1]: Audit color/ordinal shortcuts, including highlight metadata in raw DXF, deterministic color ordering, and the question-generation templates. }
\TODO{REVIEW [P1]: Report which entities survive truncation, the truncated-drawing fraction, and whether every queried entity and required neighbor survives.}

\paragraph{Base-1000 numeric encoding.}
Each numeric field has a fixed precision~$p$ (coordinates, lengths, radii: 3 decimal places, i.e.\ $1\,\mu\mathrm{m}$ resolution; angles: 1 decimal place; counts: 0).
\TODO{REVIEW [P1]: Document unit normalization and unitless/mixed-unit handling.}
We quantize~$x$ as~$\bar{x}=\mathrm{round}(x,p)$ and encode~$|\bar{x}|$ in base 1000: integer chunks are ordered from most to least significant, while fractional digits are grouped into $\lceil p/3\rceil$ chunks in reverse order. Negative values are marked with a special symbol.
Each chunk value~$c\in\{0,\dots,999\}$ maps to a dedicated vocabulary symbol~$\langle g_c\rangle$. For example,
\begin{equation*}
413.640 \;\longrightarrow\; [413][640] \;\longrightarrow\; \langle g_{413}\rangle\langle g_{640}\rangle \quad(\text{2 tokens}).
\end{equation*}
The encoding is invertible at the given precision, $\mathrm{decode}(\mathrm{enc}(x))=\bar{x}$: once the entity fields have been abstracted, quantization is the only lossy step of the numeric encoding, and nothing is lost relative to the quantized value~$\bar{x}$.

\TODO{REVIEW [P1]: Confirm the implemented rounding rule, carry handling, negative zero, mandatory zero chunks, field delimiters, and fractional padding (e.g., whether 12.3 degrees is [12][3] or [12][300]). Add round-trip examples including 0, negative values, 0.001, and values above 999 before asserting invertibility.}
\TODO{REVIEW [P1]: Check labels against quantized geometry: derived distances, angular quantities, and ratios can amplify quantization error. }

\paragraph{Vocabulary.}
The geo vocabulary has 1,036 symbols: 1,000 chunk symbols, 20 field markers, and 16 entity-type symbols.
It is merged into the VLM tokenizer (the 27B tokenizer has 248,078 entries before padding; adding the 1,036 geo symbols and resizing the embeddings gives a total of 249,114), and the embedding matrix is expanded accordingly.
The embeddings of geo tokens are ordinary trainable parameters.

\paragraph{Sequence length and output vocabulary.}
Abstraction and geo-token encoding reduce the median input from 166k raw-DXF tokens to 21.6k geo tokens. This is not lossless—unimportant content is trimmed and numerical values retain 0.001 mm precision.

Geometric values are read as chunk symbols, while answers are generated as ordinary text using the backbone's native vocabulary. For example, the model learns to map $\langle g_{413}\rangle\langle g_{640}\rangle$ to \texttt{413.640}. Digit-containing answer tokens are up-weighted during training to emphasize numerical fidelity.

\subsection{Model Architecture}
\label{sec:architecture}

\paragraph{Base VLM.}
\TODO{REVIEW [P1]: Record the exact checkpoint, config, tokenizer, processor, and software revisions. The model card is a source, not the experiment manifest. }
We build on Qwen3.8-27B~\cite{qwen38}, whose language model
comprises 48 linear-attention layers (gated DeltaNet recurrence) and 16 full-attention layers (layer indices $\{3,7,\dots,63\}$), with a hidden size of 5120, 24 query heads, 4 KV heads, and a head dimension of 256.
The vision tower uses a patch size of 16 with $2\times2$ merging; a $2000\times2000$ rendering yields about 3.8k image tokens.
The geo stream is concatenated into the prompt at the position where the geometry is provided, and image, geo, and question tokens attend to one another within the same causal sequence.
\TODO{REVIEW [P1]: Supply the exact prompt order, image resizing, position IDs,
attention masks, and answer format. Bidirectional memory must contain only
the input geometry, never answer tokens or data from another packed example.}
For the median training drawing (21.6k geo tokens $+$ 3.8k image tokens), the context is about 25k tokens.

\paragraph{GeoEncoder.}
Raw geo-token embeddings are context-free: one number is split across several chunks, and 
the fields of an entity are represented by independent symbols. We contextualize them with a 6-layer bidirectional encoder:
\begin{equation}
M = f_{\mathrm{geo}}\bigl(E[G]\bigr) \in \mathbb{R}^{|G|\times d},
\label{eq:geoenc}
\end{equation}
where $E$ is the embedding lookup and $G$ is the set of geo positions.
The GeoEncoder consists of 6 layers initialized from the first 6 full-attention layers of the LLM. We enable bidirectional attention (\texttt{is\_causal = False})  and reset positional indices within each segment. The initialization allows the encoder to reuse the LLM's learned representation rather than learning it from scratch.


\paragraph{Gated cross-attention bridge.}
At 8 full-attention layers $\{3,11,19,27,35,43,51,59\}$, we insert a cross-attention sublayer between self-attention and the MLP:
\begin{equation*}
\begin{aligned}
h' &= \mathrm{LN}_{\mathrm{xa}}(h_\ell),\\
A &= \mathrm{Attn}\bigl(q = W_q^{\ell} h',\; k = W_k^{\ell} M,\; v = W_v^{\ell} M\bigr),\\
h_\ell &\leftarrow h_\ell + \gamma_\ell\, W_o^{\ell} A, \qquad \gamma_\ell\in\mathbb{R},\ \gamma_\ell\leftarrow 0\ \text{at initialization.}
\end{aligned} 
\end{equation*}
We use grouped-query attention with 24 query heads, 4 KV heads, and a head dimension of 256, applying RMSNorm to queries and keys. No positional encoding is applied on the memory side, as positional information is already contextualized within~$M$ and the LLM queries by content.
The memory~$M$ is computed once per forward pass and shared by all bridge layers; each has its own projections $W_q^\ell, W_k^\ell, W_v^\ell, W_o^\ell$ and gate~$\gamma_\ell$.
\TODO{[P1] Report the number of added parameters (GeoEncoder, bridges, geo embeddings) and the latency / memory overhead for a 25k--50k context.}
\TODO{REVIEW [P1]: Report added parameters by component and measured training / inference latency and peak memory at 25k and 50k. Token compression alone does not demonstrate lower compute or memory use.}

\paragraph{Adaptation to hybrid attention.}
Linear-attention (recurrent) layers can neither be made bidirectional cheaply nor can they conveniently host a cross-attention sublayer, so both the source layers for the GeoEncoder and the bridge positions are taken from the full-attention layers.
On the hybrid 27B model, the encoder copies the first 6 full-attention layers $\{3,7,11,15,19,23\}$, and bridges are installed at every second full-attention position.
The added modules inherit their dimensional configurations from the pretrained backbone.

\paragraph{Output head.}
Logits are computed only at the supervised answer positions, avoiding the memory overhead of computing full-vocabulary logits for the long input sequence.

\paragraph{Initialization property.}
Geo tokens use the backbone's native embedding and sequence pathway, while the bridge provides an additional content-based route to the complete geometric stream. Because all gates are initialized to zero, the bridge is initially inactive, and the modified model reproduces the base model on text-only inputs. This is strictly an initialization property: subsequent full fine-tuning may still change general capabilities. 

\subsection{Training}
\label{sec:training}

\paragraph{Training data.}
The task corpus derives from the training portion of the filtered pool (Sec.~\ref{sec:filtering}): the final stage uses 4,947 programmatically scored color-anchored QA pairs, mixed with reasoning-distilled data and general-instruction replay.
Training and evaluation sets are disjoint at the drawing level.
Earlier stages use synthetic tasks, including chunk arithmetic and entity localization over geo streams of increasing length, without requiring manual annotation.
\TODO{REVIEW [P0]: Verify drawing-level isolation for ALL stages, semantic generation, replay, validation, and checkpoint selection; provide the split manifest. The held-out drawings must not appear in earlier localization stages.}

\paragraph{Objective.}
\label{sec:objective}
Let $y_t$ be the answer token at position $t$, and let $\hat y_t$ denote the corresponding model prediction. We use a token-weighted cross-entropy
\begin{equation*}
\mathcal{L}  =
\frac{\sum_{t} w_t \,\mathrm{CE}\bigl(y_t, \hat y_t\bigr)}{\sum_{t} w_t}, 
w_t  = \begin{cases}\lambda  y_t & \text{ contains digits} \\ 1 & \text{otherwise,}\end{cases}
\end{equation*}
with $\lambda = 3$.
Numerical fidelity is central to this task family: answers are accepted only within one part in a thousand, so digit-level errors, such as reading a radius of 11.311 as 31.311, are incorrect, and answer tokens containing digits are up-weighted relative to format tokens.

\paragraph{Curriculum.}
Training proceeds from numerical decoding to entity localization at increasing sequence lengths, and finally to color-anchored QA with reasoning distillation (Table~\ref{tab:curriculum}). Ground truth for P1--P7 is generated programmatically; P8 combines 4,947 geometric QA pairs with model-verified semantic reasoning data. All stages use general-instruction replay.


\begin{table*}[ht]
\centering
\footnotesize
\setlength{\tabcolsep}{3pt}
\begin{tabular}{l l l l l}
\toprule
Stage & Task & Capability trained & Metric & Result \\
\midrule
P1--P2 & Chunk arithmetic & numerical fidelity & chunk-decode acc & 0.99 \\
P3 & Multi-chunk floats & multi-digit composition & chunk-decode acc & 1.00 \\
P4 & Single-entity localization & in-context retrieval & locate acc. & 0.98 \\
P5 & Localization, geo $\leq$500 & retrieval under length & locate acc. & 0.975\\
P6 & Localization, geo $\leq$10k  & retrieval under length & locate acc. &  0.991 \\
P7 & Localization, geo $\leq$50k & retrieval under length & locate acc. & 0.985 \\
P8 & Color-anchored QA + reasoning distillation & cross-modal capabilities
& exact match & 0.821 \\
\midrule
\multicolumn{5}{@{}l}{\emph{Single-variable ablation: no curriculum}}\\
Union & Localization plus all P1--P7 data, single-stage  & — & locate acc. & 0.34 \\
\bottomrule
\end{tabular}

\caption{Training curriculum and stage-wise held-out accuracy. Each stage resumes from the previous checkpoint and uses general-instruction replay. P8 reports accuracy on the 290-question geometric test set; earlier stages report task-specific generator-held-out accuracy. The Union row combines all P1--P7 data into a single-stage mixture, reaching only 0.34 locate accuracy versus 0.985 for the staged curriculum.}


\TODO{REVIEW [P1]: Give held-out sample counts, generator seeds, per-stage training examples/epochs/steps, and a common P7 evaluation set for the Union comparison. }

\label{tab:curriculum}
\end{table*}

\paragraph{Optimization and replay.}
Each stage resumes from the previous checkpoint and mixes the main task with general-instruction replay data at a 1:1 ratio, using alternating dual-pool scheduling.
We use separate learning rates for five parameter groups
(LLM $5\times10^{-6}$; GeoEncoder $5\times10^{-5}$; bridge $10^{-4}$; gates $5\times10^{-4}$; geo-token embeddings $10^{-5}$), with cosine decay, 40 warmup steps, and gradient clipping at 1.0.
The model is fully fine-tuned with bf16, gradient checkpointing, and ZeRO-3 with CPU-offloaded AdamW on 16 GPUs; the P1--P7 ladder takes approximately five days,  followed by approximately 40 hours for the final stage on the same cluster. All reported results are based on a single run using a fixed random seed.


\paragraph{Curriculum control.}
To isolate the effect of the curriculum structure from data exposure, we combine all P1--P7 training data into a single-stage mixture and train until convergence. Despite having access to every stage's data, this control reaches a locate accuracy of only 0.34, whereas the staged curriculum reaches 0.985. The gap suggests that progressive staging, rather than data exposure alone, is important for long-stream retrieval.
\section{\benchmark{} Benchmark}
\label{sec:bench}

The evaluation dataset is established through drawing selection and question construction, as detailed below.

\subsection{Data Sources and Filtering}
\label{sec:filtering}
We collected 1,077 publicly available mechanical-part and assembly drawings with corresponding DXF files. Qwen3.8-Max assessed drawing quality across four dimensions: legibility, geometric consistency, completeness, and manufacturability. Low-quality or unsuitable drawings were excluded following expert review, resulting in 904 retained drawings.

The retained drawings were partitioned at the drawing level into 782 training drawings (86.5\%) and 122 held-out validation drawings (13.5\%), with no drawing overlap between the two subsets. The training split yielded 4,947 color-anchored geometric QA pairs alongside semantic reasoning data, while the validation split was used to construct a 290-question evaluation set. Data leakage is prevented as a result.

The exclusion of low-quality drawings limits the benchmark's representation of degraded scans, where the DXF channel may offer the greatest benefit. This limitation is discussed in Sec.~\ref{sec:conclusion}.

\subsection{VQA Construction}
\label{sec:vqa}
Existing drawing VQAs mainly focus on looking up and restating annotations~\cite{kou2026mechvqa}. 
We  construct two question types that focus more on geometric and semantic details.

\paragraph{(a) Color-anchored geometric QA.}
It anchors one or two entities by color and asks for a property, an identity, or a derived quantity, with every answer computed exactly from the DXF. 
Answers are short and verifiable (a color word, a number, or an option letter). This family serves as the main training task and as the reported evaluation.
The data are built in four steps: rule-based selection, color rendering, analytic evaluation, and polishing.
In the selection stage, a program parses the DXF, removes auxiliary line segments that are not part of the contours according to rules, and, with a fixed random seed,
constructs a candidate set consisting of circles, arcs, and line segments, of which one or two are chosen as targets.
In the rendering stage, the selected entities are drawn in distinct highlight colors, so a question can refer to them unambiguously by color while the question text never mentions the answer.
In the evaluation stage, the ground truth--a color assignment, a geometric parameter, or a computed quantity such as a distance, area, perimeter, or ratio--is computed exactly by a geometry program from the DXF.
In the polishing stage, a rule-based template generates the question stem, which Qwen3.8-flash rewrites into natural phrasing.
All answers are therefore exact by construction, and the LLM participates only in the final polishing step.
The questions cover the four capability dimensions defined in Sec.~\ref{sec:setup} (anchored lookup, reverse lookup, geometric computation, and relational reasoning); the training corpus contains 4,947 pairs, and the 290 evaluation questions are derived from the held-out drawings.

\TODO{REVIEW [P1]: Audit rewritten stems for radius/diameter, target-color, unit, and
relation changes; report sample size, error rate, correction/rejection policy.
Specify geometry-kernel tolerances and handling of degenerate entities.}

\paragraph{(b) semantic QA requiring engineering reasoning.}
It requires integrating information scattered across views and technical requirements to carry out engineering-level reasoning such as dimension checking and data self-consistency verification. This family serves as reasoning-distilled training data.
Questions are generated by a four-stage pipeline of planning, question generation, answer generation, and verification.
In the planning stage, the DXF is parsed to extract geometric entities, dimension annotations, and text notes, and a mapping is built between each entity and its pixel coordinates in the image.
A Qwen3.7-plus agent takes the parsing results and the coordinate mapping as retrieval targets, gathers evidence through multi-round tool calls, selects engineering aspects, and forms a question plan with evidence citations so that every question has an explicit geometric or textual basis.
In the question-generation stage, Qwen3.8-Max drafts questions according to the plan; in the answering stage, Qwen3.8-Max answers them independently.
In the verification stage, to avoid bias, a model different from those used for generation and answering adjudicates each answer against the original evidence: questions answerable from DXF data alone are verified by GLM-5.2, whereas questions that require understanding the drawing are verified by the vision-capable Kimi-k3.
\TODO{REVIEW [P1]: Report the semantic-data funnel, accepted count, disagreement
policy, teacher/verifier versions and prompts, and an independent human audit.}
These questions are used as the reasoning-distillation component of the final training stage (Sec.~\ref{sec:training}); they are not part of the exact-match evaluation, and their role is to teach reasoning format and engineering semantics rather than exact values.

\begin{figure}[t]
\centering
\includegraphics[width=0.98\linewidth]{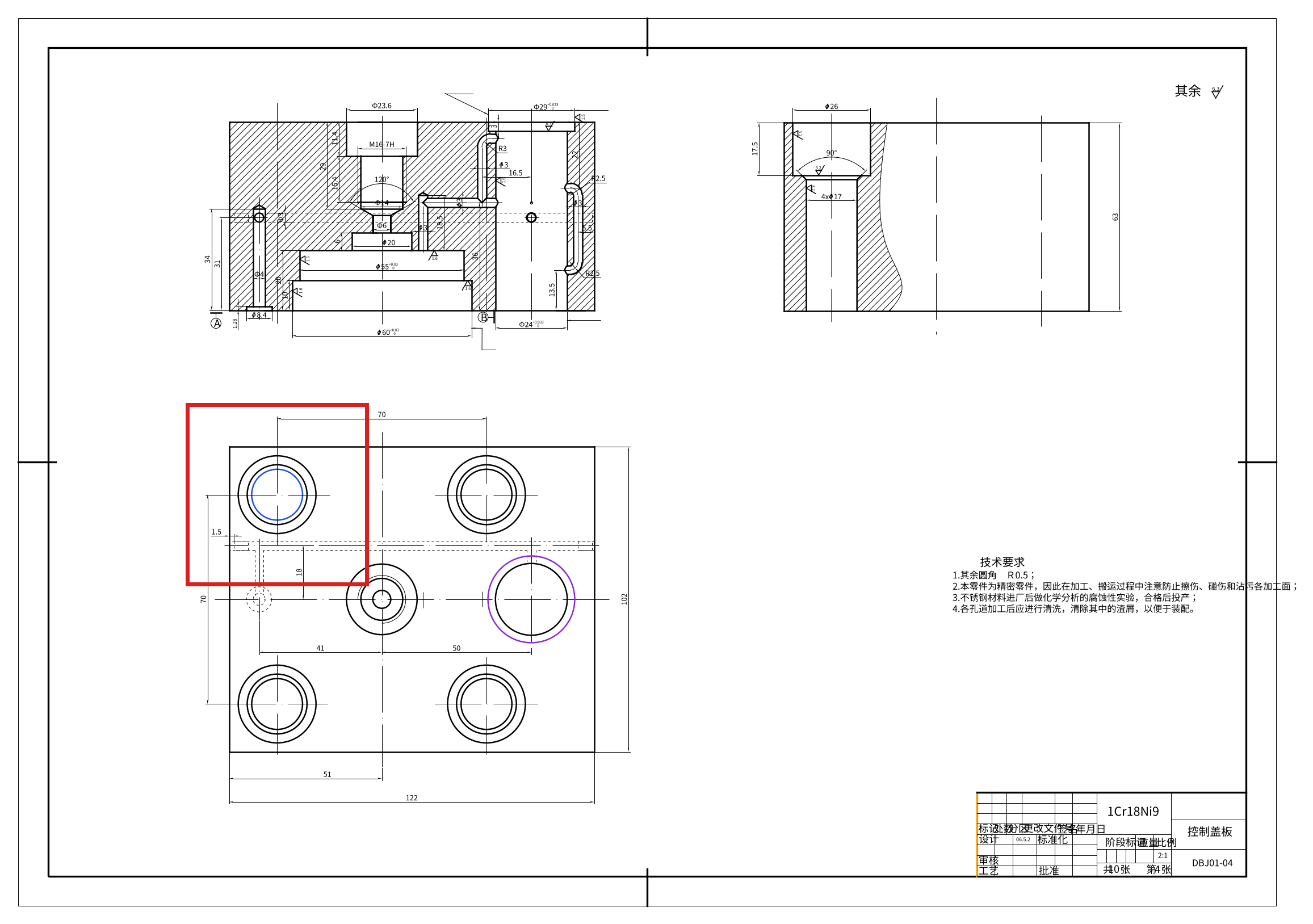}
\caption{An A1.03 anchored-lookup question from \benchmark:
  \emph{``What is the diameter (in mm) of the blue full circle in the drawing?
  Select the correct option. A.~8\,mm \; B.~6.7782\,mm \; C.~34\,mm \; D.~52\,mm.''}
  Ground truth: C (34\,mm). The red box marks the queried entity for illustration only; it is not part of the model input.}
\label{fig:bench-examples}
\end{figure}


\section{Experiments}
\label{sec:exp}

\subsection{Experimental Setup}
\label{sec:setup}

\paragraph{Evaluation data and protocol.}
The final evaluation uses 290 color-anchored geometric QA questions derived from the held-out portion (Sec.~\ref{sec:filtering}).
The evaluation is designed to be discriminative among models with different geometric reasoning capabilities and covers four capability dimensions: anchored lookup, reverse lookup, geometric computation, and relational reasoning (described below).
All ground truths are computed programmatically from the DXF, and the rendering pipeline is the same as in training.
The question text does not reveal the answer: it names the anchor (a color or an exact numerical condition) but never the value or color being asked for, so the model must obtain it from the rendered image and the geometric data.


\paragraph{Scoring.}
All predictions are processed by the same deterministic answer extractor and scoring script. A numerical prediction $\hat{y}$ is accepted when
\[
|\hat{y}-y|\leq \max(0.011,10^{-3}|y|),
\]
multiple-choice and enumeration answers require exact option matches. No LLM is used for scoring.

\TODO{REVIEW [P0]: Document answer extraction, unit conversion, per-field tolerances,
 tuple/all-fields aggregation, non-finite/unparseable output handling, and API
 failures/timeouts. A fixed 0.011 has different meanings for mm, mm$^2$, and ratios.
 For y=0.27 it permits about 4.1\% relative error, not uniformly 0.1\%. }

\paragraph{Capability dimensions.}
We partition the evaluation into four mutually exclusive categories: \emph{anchored lookup} (A1), which reads a geometric property of a color-highlighted entity; \emph{reverse lookup} (A2), which identifies the highlighted entity satisfying an exact DXF condition; \emph{geometric computation} (G), which derives distances, areas, perimeters, extrema, differences, or ratios from one or two entities; and \emph{relational reasoning} (I2), which filters entities by a structural relation before producing the answer. Together, these categories cover all evaluation questions.

\paragraph{Compared methods.}
We compare the following configurations, all evaluated on exactly the same questions and scoring script:
\begin{itemize}
\item \textbf{\method{} (Ours)}: Qwen3.8-27B backbone + geo tokenizer + GeoEncoder + gated cross-attention (Sec.~\ref{sec:method}), trained with the P1--P8 curriculum (Sec.~\ref{sec:training}); the input is the rendered image and the geo token stream.
\item \textbf{Text-SFT (geometry pathway ablation)}: removes the entire geometry pathway—the geo tokenizer, GeoEncoder, and cross-attention are all removed—and uses the raw DXF text and rendered image directly as prompt input, with SFT on the same backbone and the same training data.

\TODO{REVIEW [P0]: Confirm actual Text-SFT truncation from logs: the prior draft said
40k characters, but the current active protocol omitted it. Report retained
entities/tokens and query coverage for every method, and whether all P1--P8
examples have equivalent text/control versions. Add a field-matched abstracted-
text control and an image-only SFT control for stronger attribution.}

\item \textbf{Qwen3.8-Max}: a commercial closed-source flagship model, zero-shot, with the rendered image + the complete raw DXF text as input. 
\item \textbf{Qwen3.8-27B base}: the un-fine-tuned backbone, zero-shot, with the rendered image + the complete raw DXF text as input; it isolates the effect of training.
\end{itemize}

\paragraph{Implementation details.}
Training and inference settings follow the training section (16 GPUs with ZeRO-3, five learning-rate groups, an effective batch size of 128 to 256, and a maximum sequence length of 65k).
Inference uses greedy decoding with a maximum generation length of 2048 tokens; Qwen3.8-Max and the base model are queried through APIs. 

\TODO{ REVIEW [P1]: Verify local decoding and specify exact API model IDs/dates,
temperature, reasoning mode/budget, output cap, retries, and prompt templates.
 Report context limits and accepted/truncated/failed calls; a 166k-token median
 raw file cannot be assumed to fit a 65k local sequence budget.
 Model-family aliases can change snapshots; recover the IDs from experiment
 logs rather than assigning today's checkpoint retroactively. Provider notice:
}

\subsection{Main Results}
\label{sec:main}

\begin{table*}[t]
\centering
\footnotesize
\setlength{\tabcolsep}{3pt}
\begin{tabular}{@{}llcccccc@{}}
\toprule
Method & Input & Training & Overall & Anchored & Reverse  & Geometric  & Relational  \\
& & & & lookup & lookup & computation & reasoning \\
\midrule
\multicolumn{8}{@{}l}{\emph{Zero-shot references}}\\
Qwen3.8-27B (base) & image only & — & 36.6 & 43.5 & 45.5 & 22.5 & 15.0 \\
Qwen3.8-27B (base) & image + raw DXF text & — & 51.7 & 65.2 & 49.6 & 40.0 & 65.0 \\
Qwen3.8-Max & image + raw DXF text & — & 67.2 & 78.3 & 70.2 & \textbf{47.5} & \textbf{90.0} \\
\midrule
\multicolumn{8}{@{}l}{\emph{Fine-tuned controls on the same data (Qwen3.8-27B backbone)}}\\
Text-SFT (27B) & image + raw DXF text & SFT & 79.0 & 91.3 & 98.3 & 40.0 & 75.0 \\
\midrule
\multicolumn{8}{@{}l}{\emph{Ours}}\\
\method & image + geo tokens & SFT & \textbf{82.1} & \textbf{92.8} & \textbf{100.0} & \textbf{47.5} & 75.0 \\
\midrule
\# test questions & & & 290 & 69 & 121 & 80 & 20 \\
\bottomrule
\end{tabular}
\vspace{2mm}
\caption{Results on the 290 color-anchored in-distribution test questions (exact-scoring accuracy, \% 
). The fine-tuned controls and our method share the backbone and the training data; the Text-SFT row is the joint ablation of the three components of the geometry pathway (geo tokenizer, GeoEncoder, cross-attention). 95\% bootstrap CIs (10k resamples): Ours [77.6, 86.6], Text-SFT [74.1, 83.4], Qwen3.8-Max [62.8, 71.7]. The difference to Text-SFT is 3.1 points (CI [0.3, 6.2]).}
\label{tab:main}
\end{table*}

The main results shown in Table~\ref{tab:main} indicate that \method{} achieves 82.1\% overall accuracy (238/290), compared with 51.7\% for the zero-shot base with raw DXF and 79.0\% for Text-SFT (229/290). The 3.1-point gap over Text-SFT represents nine additional correct answers: one in anchored lookup, two in reverse lookup, six in geometric computation, and none in relational reasoning. 

For both fine-tuned configurations, geometric computation remains the weakest category: \method{} scores 47.5\%, compared with 40.0\% for Text-SFT. Its 100.0\% reverse-lookup score is based on 121 test questions. The relational category contains 20 questions.

\begin{figure*}[htb]
\centering
\includegraphics[width=0.98\textwidth,trim=0bp 44.47bp 0bp 0bp,clip]{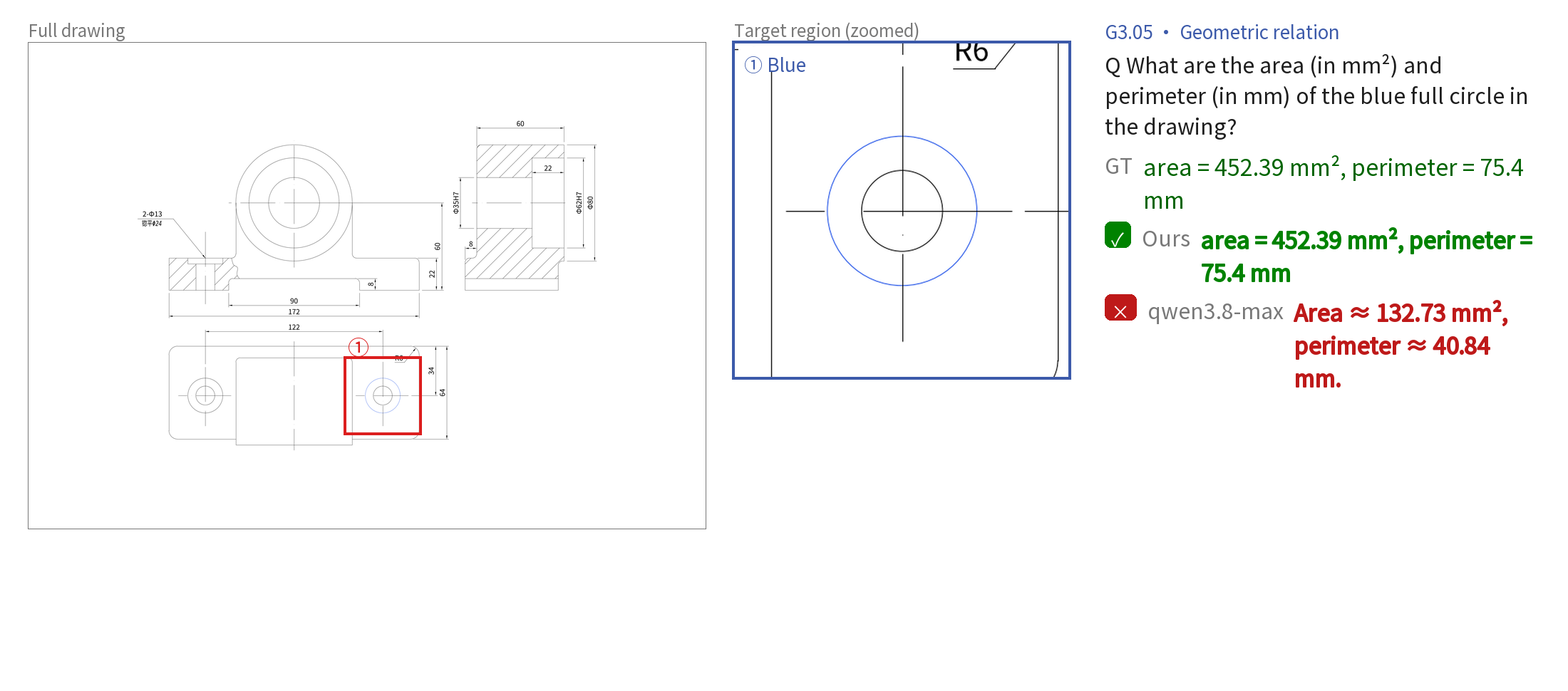}
\caption{One example. Left: the full drawing (the red box marks the target primitive involved in the question); middle: zoomed-in view of the target region (the border color is the color of the primitive); right: the question, the ground truth (GT), and the answers of our method and Qwen3.8-Max. Success—geometric computation (G3.05): 
the area and perimeter predicted by our method match the ground truth exactly (452.39\,mm$^2$, 75.4\,mm), whereas Qwen3.8-Max deviates substantially (132.73\,mm$^2$, 40.84\,mm). }
\label{fig:qual}
\end{figure*}

\subsection{Qualitative Analysis}
\label{sec:qual}


Selected from the raw model outputs of the 290-question final evaluation, Fig.~\ref{fig:qual} shows a successful example.
In the success case (geometric computation), the model correctly performs color anchoring and computation: it locates the blue full circle in the rendered image, and both the area and the perimeter match the DXF ground truth exactly (452.39\,mm$^2$, 75.4\,mm), whereas Qwen3.8-Max gives values that deviate substantially (132.73 vs.\ 452.39\,mm$^2$ for the area).

\section{Conclusion and Limitations}
\label{sec:conclusion}

We presented \method, which combines compact DXF-derived geo tokens, a bidirectional GeoEncoder, and gated cross-attention for precise engineering-drawing QA. On the 290-question geometric test set, it achieves 82.1\% accuracy, compared with 79.0\% for a raw-DXF Text-SFT control. The result suggests that compact geometric representations can improve context efficiency and retrieval. We also introduced \benchmark, built from 904 real drawings.

The evaluation remains limited to templated, in-distribution questions, and the geo stream discards unsupported DXF structures and truncates sequences beyond 50k tokens. Future work will isolate the contributions of individual components (geo tokens, GeoEncoder, and the bridge), evaluate semantic and out-of-distribution questions, improve numerical computation through symbolic tools, extend entity and annotation coverage, and test robustness to low-quality renderings as well as missing or misaligned DXF inputs.

\clearpage

\section*{LLM Usage Statement} 
ChatGPT and Claude assisted with manuscript review, figure preparation, translation, and proofreading; Codex assisted with technical review and source revisions. In the research pipeline, Qwen3.8-Max was used for drawing-quality assessment and semantic question/answer generation, Qwen3.7-plus for question planning, Qwen3.8-flash for question rewriting, and GLM-5.2 and Kimi-k3 for model-based verification, as described in Sec.~\ref{sec:bench}.
The authors have verified all technical content, experiments, and citations and take full responsibility for them.

{
    \bibliographystyle{ieeenat_fullname}
    \bibliography{references}

@String(ICCV= {Int. Conf. Comput. Vis.})

@String(ECCV= {Eur. Conf. Comput. Vis.})

@String(ICLR = {Int. Conf. Learn. Represent.})

@String(ICCV  = {ICCV})

@String(ECCV  = {ECCV})

@String(ICLR  = {ICLR})

@inproceedings{kou2026mechvqa,
  title     = {{MechVQA: Benchmarking and Enhancing Multimodal LLMs on Comprehensive Mechanical Drawing Understanding}},
  author    = {Kou, Qian and Shi, Xiaofeng and Li, Yulin and Qiu, Xiaosong and Wang, Xinyang and Zhou, Hua and Dongxing, Cao},
  booktitle = {Proceedings of the 43rd International Conference on Machine Learning (ICML)},
  year      = {2026},
  eprint    = {2605.30794},
  archivePrefix = {arXiv}
}

@article{kondratenko2026aecvbench,
  title   = {{AECV-Bench: Benchmarking Multimodal Models on Architectural and Engineering Drawings Understanding}},
  author  = {Kondratenko, Aleksei and Birhane, Mussie and Hsain, Houssame E. and Maciocci, Guido},
  journal = {arXiv preprint arXiv:2601.04819},
  year    = {2026}
}

@inproceedings{seff2022vitruvion,
  title     = {{Vitruvion: A Generative Model of Parametric CAD Sketches}},
  author    = {Seff, Ari and Zhou, Wenda and Richardson, Nick and Adams, Ryan P.},
  booktitle = {International Conference on Learning Representations (ICLR)},
  year      = {2022},
  eprint    = {2109.14124},
  archivePrefix = {arXiv}
}

@article{seff2020sketchgraphs,
  title   = {{SketchGraphs: A Large-Scale Dataset for Modeling Relational Geometry in Computer-Aided Design}},
  author  = {Seff, Ari and Ovadia, Yaniv and Zhou, Wenda and Adams, Ryan P.},
  journal = {arXiv preprint arXiv:2007.08506},
  year    = {2020}
}

@misc{lambourne2021brepnet,
      title={BRepNet: A topological message passing system for solid models}, 
      author={Joseph G. Lambourne and Karl D. D. Willis and Pradeep Kumar Jayaraman and Aditya Sanghi and Peter Meltzer and Hooman Shayani},
      year={2021},
      eprint={2104.00706},
      archivePrefix={arXiv},
      primaryClass={cs.LG},
      url={https://arxiv.org/abs/2104.00706}, 
}

@misc{qin2025drawing2cadsequencetosequencelearningcad,
      title={Drawing2CAD: Sequence-to-Sequence Learning for CAD Generation from Vector Drawings}, 
      author={Feiwei Qin and Shichao Lu and Junhao Hou and Changmiao Wang and Meie Fang and Ligang Liu},
      year={2025},
      eprint={2508.18733},
      archivePrefix={arXiv},
      primaryClass={cs.CV},
      url={https://arxiv.org/abs/2508.18733}, 
}

@misc{doris2025cadcoderopensourcevisionlanguagemodel,
      title={CAD-Coder: An Open-Source Vision-Language Model for Computer-Aided Design Code Generation}, 
      author={Anna C. Doris and Md Ferdous Alam and Amin Heyrani Nobari and Faez Ahmed},
      year={2025},
      eprint={2505.14646},
      archivePrefix={arXiv},
      primaryClass={cs.CV},
      url={https://arxiv.org/abs/2505.14646}, 
}

@inproceedings{wu2024eccv-cadvlm,
  title     = {CadVLM: Bridging Language and Vision in the Generation of Parametric CAD Sketches},
  author    = {Wu, Sifan and Khasahmadi, Amir Hosein and Katz, Mor and Jayaraman, Pradeep Kumar and Pu, Yewen and Willis, Karl D.D. and Liu, Bang},
  booktitle = {Proceedings of the European Conference on Computer Vision (ECCV)},
  year      = {2024},
  doi       = {10.1007/978-3-031-72897-6_21},
  url       = {https://mlanthology.org/eccv/2024/wu2024eccv-cadvlm/}
}

@inproceedings{wang2026cadtokenizertextbasedcadprototyping,
      title={{CAD-Tokenizer}: Towards Text-based {CAD} Prototyping via Modality-Specific Tokenization}, 
      author={Wang, Ruiyu and Sun, Shizhao and Ma, Weijian and Bian, Jiang},
             booktitle={International Conference on Learning Representations (ICLR)},
      year={2026},
      eprint={2509.21150},
      archivePrefix={arXiv},
}

@misc{carrara2024vectorgraphnetgraphattentionnetworks,
      title={VectorGraphNET: Graph Attention Networks for Accurate Segmentation of Complex Technical Drawings}, 
      author={Carrara, Andrea and Nousias, Stavros and Borrmann, André},
      year={2024},
      eprint={2410.01336},
      archivePrefix={arXiv},
      primaryClass={cs.CV},
      url={https://arxiv.org/abs/2410.01336}, 
}

@misc{wu2021deepcaddeepgenerativenetwork,
      title={DeepCAD: A Deep Generative Network for Computer-Aided Design Models}, 
      author={Wu, Rundi and Xiao, Chang and Zheng, Changxi},
      year={2021},
      eprint={2105.09492},
      archivePrefix={arXiv},
      primaryClass={cs.CV},
      url={https://arxiv.org/abs/2105.09492}, 
}

@inproceedings{qiu2025can,
  title={Can large language models understand symbolic graphics programs?},
  author={Qiu, Zeju and Liu, Weiyang and Feng, Haiwen and Liu, Zhen and Xiao, Tim and Collins, Katherine and Tenenbaum, Joshua B and Weller, Adrian and Black, Michael J and Sch{\"o}lkopf, Bernhard},
  booktitle={International Conference on Learning Representations},
  volume={2025},
  pages={26265--26311},
  year={2025}
}

@inproceedings{asgari2024determine,
  title={How to determine the preferred image distribution of a black-box vision-language model?},
  author={Asgari, Saeid and Lambourne, Joseph George and Mongkhounsavath, Alana},
  booktitle={Neurips Safe Generative AI Workshop 2024},
  year={2024}
}

@inproceedings{kienle2025querycad,
  title={Querycad: Grounded question answering for cad models},
  author={Kienle, Claudius and Alt, Benjamin and Katic, Darko and J{\"a}kel, Rainer and Peters, Jan},
  booktitle={2025 IEEE International Conference on Robotics and Automation (ICRA)},
  pages={5798--5805},
  year={2025},
  organization={IEEE}
}

@inproceedings{mallis2025cad,
  title={Cad-assistant: Tool-augmented vllms as generic cad task solvers},
  author={Mallis, Dimitrios and Karadeniz, Ahmet Serda and Cavada, Sebastian and Rukhovich, Danila and Foteinopoulou, Niki and Cherenkova, Kseniya and Kacem, Anis and Aouada, Djamila},
  booktitle={2025 IEEE/CVF International Conference on Computer Vision (ICCV)},
  pages={7284--7294},
  year={2025},
  organization={IEEE}
}

@article{chen2026unicad,
  title={UniCAD: A Unified Benchmark and Universal Model for Multi-Modal Multi-Task CAD},
  author={Chen, Jingyuan and Jin, Sheng and Sun, Haopeng and Liu, Wentao and Qian, Chen},
  journal={arXiv preprint arXiv:2606.05058},
  year={2026}
}

@article{niu2026creft,
  title={Creft-cad: Boosting orthographic projection reasoning for cad via reinforcement fine-tuning},
  author={Niu, Ke and Chen, Zhuofan and Yu, Haiyang and Chen, Yuwen and Fu, Teng and Zhao, Mengyang and Li, Bin and Xue, Xiangyang},
  journal={Advances in Neural Information Processing Systems},
  volume={38},
  pages={82608--82630},
  year={2026}
}

@inproceedings{alayrac2022flamingo,
  title     = {Flamingo: a Visual Language Model for Few-Shot Learning},
  author    = {Alayrac, Jean-Baptiste and Donahue, Jeff and Luc, Pauline and Miech, Antoine and Barr, Iain and Hasson, Yana and Lenc, Karel and Mensch, Arthur and Millican, Katherine and Reynolds, Malcolm and others},
  booktitle = {Advances in Neural Information Processing Systems (NeurIPS)},
  year      = {2022}
}

@article{golkar2023xval,
  title   = {{xVal}: A Continuous Number Encoding for Large Language Models},
  author  = {Golkar, Siavash and Pettee, Mariel and Eickenberg, Michael and Bietti, Alberto and Cranmer, Miles and Krawezik, Geraud and Lanusse, Francois and McCabe, Michael and Ohana, Ruben and Parker, Liam and others},
  journal = {arXiv preprint arXiv:2310.02989v1},
  url     = {https://arxiv.org/abs/2310.02989v1},
  year    = {2023}
}

@inproceedings{schwartz2024numerologic,
  title     = {NumeroLogic: Number Encoding for Enhanced {LLMs}' Numerical Reasoning},
  author    = {Schwartz, Eli and Choshen, Leshem and Shtok, Joseph and Doveh, Sivan and Karlinsky, Leonid and Arbelle, Assaf},
  booktitle = {Proceedings of the Conference on Empirical Methods in Natural Language Processing (EMNLP)},
  year      = {2024}
}

@article{singh2024tokenization,
  title   = {Tokenization Counts: the Impact of Tokenization on Arithmetic in Frontier {LLMs}},
  author  = {Singh, Aaditya K. and Strouse, DJ},
  journal = {arXiv preprint arXiv:2402.14903},
  year    = {2024}
}

@misc{qwen38,
    title = {{Qwen3.8-Max}: A New Bar for Coding and Cowork},
    url = {https://qwen.ai/blog?id=qwen3.8},
    author = {{Qwen Team}},
    month = {August},
    year = {2026}
}
}


\end{document}